%% file: main.tex
\documentclass[10pt,twocolumn,letterpaper]{article}
\usepackage[T1]{fontenc}
\DeclareFontShape{OT1}{cmr}{bx}{n}{<-> ptmb8r}{}
\usepackage[pagenumbers]{template/cvpr}
\usepackage{graphicx}
\graphicspath{{figures/}}
\usepackage{cuted}
\usepackage{caption}
\usepackage{amsmath,amssymb}
\usepackage{algorithm,algpseudocode}
\usepackage{booktabs,tabularx,multirow,makecell,array}
\usepackage{xcolor}
\usepackage{microtype}
\usepackage{needspace}
\definecolor{cvprblue}{rgb}{0.21,0.49,0.74}
\usepackage[pagebackref,breaklinks,colorlinks,allcolors=cvprblue]{hyperref}

\newcolumntype{Y}{>{\raggedright\arraybackslash}X}
\hypersetup{pdftitle={CrossViewReasoner: Spatial Reasoning for Active Perception},pdfauthor={Zhongyao Tuo, Ruiqi Yao, Xuming He, Yujiao Shi}}
\title{CrossViewReasoner: Spatial Reasoning for Active Perception}
\author{Zhongyao Tuo\qquad Ruiqi Yao\qquad Xuming He\qquad Yujiao Shi{\normalsize\footnotemark[3]}}
\newcommand{\paperaffiliation}{School of Information Science and Technology, ShanghaiTech University}
\newcommand{\projectlink}{\href{https://github.com/ZhongyaoTuo/CrossViewReasoner}{\sffamily github.com/ZhongyaoTuo/CrossViewReasoner}}

\makeatletter
\renewcommand{\@maketitle}{%
  \vspace*{12pt}%
  \begingroup
    \centering
    {\fontsize{18}{21}\selectfont\bfseries\@title\par}
    \vspace{16pt}
    {\fontsize{13}{15}\selectfont\@author\par}
    \vspace{6pt}
    {\fontsize{10.5}{13}\selectfont\paperaffiliation\par}
    \vspace{6pt}
    {\normalsize\projectlink\par}
  \endgroup
  \vspace{21pt}%
}
\makeatother

\usepackage[font=small]{caption}
\usepackage[font=small]{subcaption}

\begin{document}

\flushbottom
\twocolumn[{
\renewcommand{\twocolumn}[1][]{#1}
\maketitle
\begingroup
\centering
\includegraphics[width=\textwidth]{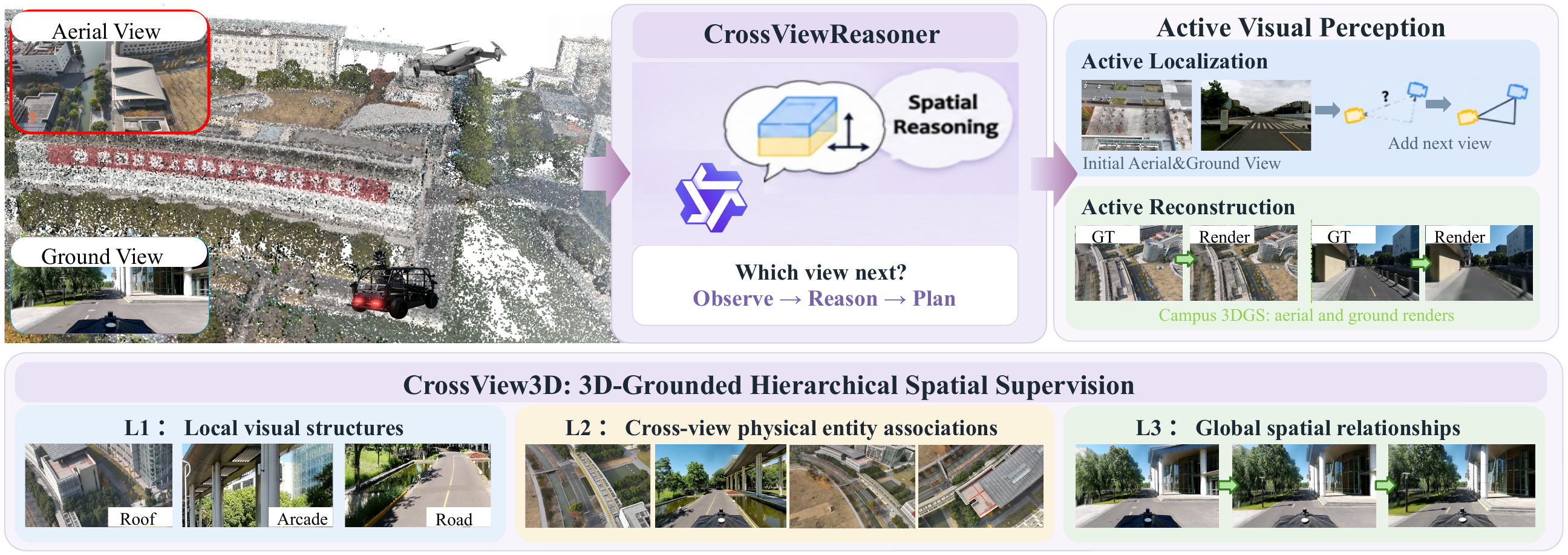}
\captionsetup{hypcap=false}
\captionof{figure}{
Trained on CrossView3D with hierarchical 3D-grounded spatial supervision, CrossViewReasoner learns transferable spatial reasoning capabilities across aerial and ground views, enabling active localization and reconstruction without task-specific fine-tuning.
}
\label{fig:teaser}
\captionsetup{hypcap=true}
\par\vspace{6pt}\endgroup
}]

\begingroup
\renewcommand{\thefootnote}{\fnsymbol{footnote}}
\footnotetext[3]{\,Corresponding author.}
\endgroup

\input{paper/sections/00_abstract}
\input{paper/sections/01_introduction}
\input{paper/updated_related_work}
\input{paper/sections/03_framework}
\input{paper/updated_experiments}

\Needspace{6\baselineskip}
\section{Conclusion}

We presented CrossViewReasoner, a framework that transfers 3D-grounded spatial reasoning to active visual perception. Fine-tuning on CrossView3D enables a single VLM to guide candidate-based selection, direct viewpoint prediction, and sequential acquisition through task-specific prompts, without additional downstream training. Experiments on SpatialUAV, cross-view localization, CARLA reconstruction, and a real-world campus demonstrate improvements over the unfine-tuned backbone.

The current study covers three UE5 training environments and evaluates real-world reconstruction on a single campus. Broader transfer to diverse environments and dynamic scenes remains to be established. Candidate-based planning is constrained by the available pool, and downstream accuracy also depends on the geometric estimator. Further evaluation should cover more scenes and acquisition settings.

The accompanying repository provides multi-view data acquisition utilities.

\clearpage

{\small
\bibliographystyle{template/ieeenat_fullname}
\bibliography{paper/references}
}

\end{document}

%% file: paper/sections/00_abstract.tex
\begin{abstract}
Visual localization and 3D reconstruction are fundamental to robotic perception in large-scale outdoor environments. Ground and aerial observations provide complementary information about the same scene, yet existing approaches primarily reason over a fixed set of acquired images and make limited use of the opportunity to actively gather additional evidence. 
In this work, we investigate whether 3D-grounded spatial reasoning can guide an agent to determine where to observe next. We introduce \textbf{CrossViewReasoner}, a framework that learns cross-view spatial reasoning from a hierarchical question-answering dataset, \textbf{CrossView3D}. The dataset provides supervision at three levels: local visual structures, cross-view physical entity associations, and global spatial relationships. 
We fine-tune a vision-language model (VLM) on CrossView3D and transfer the resulting capability to active perception through task-specific prompting, without additional viewpoint-planning supervision or task-specific parameter updates. We study two downstream tasks: cross-view active localization, in which the model selects or predicts an additional viewpoint to improve relative pose estimation, and active reconstruction, in which it repeatedly acquires informative observations to improve scene coverage and reconstruction quality. Experiments on an independent SpatialUAV benchmark demonstrate the transfer of the learned spatial reasoning capability. Further evaluations with multiple geometric pose estimators, CARLA simulation, and a real-world campus scene show that the same fine-tuned VLM can guide different viewpoint-planning interfaces and sequential observation acquisition.
\end{abstract}

%% file: paper/sections/01_introduction.tex
\section{Introduction}
\label{sec:introduction}

Aerial and ground observations provide complementary evidence for 3D perception in large outdoor environments~\cite{wang2025uavscenes,niemeijer2026goldbev}. Aerial images capture the layout of buildings, roads, and other large structures, while ground-level images reveal facades and street-level details that are difficult to observe from above. Combining these perspectives can improve visual localization and 3D reconstruction~\cite{vuong2025aerialmegadepth,jiang2025horizongs,li2023matrixcity,zhang2025crossviewgs}. However, structures that are visible from both platforms can look substantially different, and some parts of the scene may be missing from both views. These limitations affect how reliably the available observations can be related and how much of the scene they can describe.

Most cross-view 3D perception methods estimate camera poses or reconstruct scene geometry from a fixed set of images~\cite{vuong2025aerialmegadepth,wang2026crossgeo,jiang2025horizongs,wang2026urbangs,wang2024dust3r,wang2025vggt,schoenberger2016sfm,yao2018mvsnet,mildenhall2020nerf,kerbl2023gaussians}. Mobile robots can change that set by moving to acquire additional observations~\cite{chaplot2018active,guedon2023macarons}. This shifts part of the perception problem to the choice of where to observe next~\cite{bajcsy2018revisiting,placed2023activeslam,bajcsy1988active,aloimonos1988active}. A new view can help connect observations whose overlap is difficult to establish or reveal structure that the existing views leave unseen. Its value therefore depends on what has already been observed and what evidence the task still needs. Under a limited acquisition budget, the goal is to select views that address those gaps~\cite{chaplot2018active,guedon2023macarons,li2026magician,jiang2024fisherrf,denzler2002information}.

Choosing such a view requires reasoning about the scene that gave rise to the existing observations. Consider an aerial image showing a rooftop and a ground image showing a facade. Recognizing that both belong to the same building gives the planner a basis for anticipating how another viewpoint could relate them~\cite{selvaraju2021buildingnet,nyffeler2025outdoorsg}. An oblique view might capture the roofline and facade together, providing a visual link between the two observations. A view from another side might expose a surface that neither image captures. Cross-view spatial reasoning helps the planner assess these possibilities in light of the perception objective~\cite{li2026spacecast,vellamcheti2026cvt,zhao2026cov,jiang2025llmactive}.

Recent advances in vision-language models (VLMs) offer a promising foundation for spatial reasoning, enabling models to interpret visual observations and reason about relationships among objects and scene structures~\cite{chen2024spatialvlm,spatialrgpt2024,robospatial2025,zhang2025spar,liao2024spatialprompt,gao2026map2thought}. Outdoor environments pose a particular challenge when observations come from substantially different viewpoints~\cite{zhang2026spatialuav,xu2026citycube,zhang2025spatialsky,yi2026aeroground,liu2026cvsbench,liu2026links2bench}. The same physical structure can look very different from the ground and from the air. Reasoning across these views requires associating visual structures with the same physical entities~\cite{zuo2026spatialskill} and using their 3D relationships to infer how partially observed regions fit together~\cite{wald2020ssg}. These relationships can be supervised through spatial questions grounded in the underlying 3D scene. We investigate whether learning to reason about existing observations in this way can also enable a VLM to select useful new observations, without direct supervision on viewpoint decisions.

To this end, we propose \textbf{CrossViewReasoner}, a framework that transfers 3D-grounded spatial reasoning to active visual perception. We construct \textbf{CrossView3D}, a multi-view question-answering dataset whose hierarchical supervision connects local visual structures to physical entities across views and relates those entities to the broader 3D scene. This hierarchy links the visual evidence in individual images to the physical identity and spatial organization of the structures they depict. We fine-tune a VLM on CrossView3D and use task-specific prompts to apply the learned reasoning to candidate view selection and direct viewpoint prediction, without additional planner training.

We evaluate this transfer through two active 3D perception tasks with different acquisition objectives. In cross-view active localization, CrossViewReasoner selects or predicts an additional viewpoint to provide evidence that connects the initial ground and aerial observations and improves relative pose estimation. In active reconstruction, it repeatedly uses the observations acquired so far to identify views that reveal under-observed regions while maintaining geometric overlap. Experiments show improved spatial reasoning on the independent SpatialUAV benchmark~\cite{zhang2026spatialuav} and lower localization errors across both planning interfaces and three geometric estimators. The same model also improves reconstruction coverage in CARLA~\cite{dosovitskiy2017carla} and a real-world campus study, supporting the transfer of spatial reasoning to different perception objectives and sequential acquisition settings.

Our main contributions are as follows.
\begin{itemize}
\item We propose \textbf{CrossViewReasoner}, a framework that transfers spatial reasoning learned through question answering to active viewpoint selection for 3D perception without task-specific fine-tuning.
\item We introduce \textbf{CrossView3D}, a 3D-grounded question-answering dataset with hierarchical supervision over local visual structures, cross-view physical entity associations, and global spatial relationships.
\item We demonstrate improved spatial reasoning on an independent benchmark and show that the same VLM guides observation acquisition for both cross-view localization and sequential 3D reconstruction.
\end{itemize}

%% file: paper/updated_related_work.tex
\section{Related Work}
\label{sec:related}

\noindent\textbf{Spatial reasoning in vision-language models.}
Recent work has explored how to equip VLMs with spatial understanding through structured question answering and grounded visual reasoning~\cite{robospatial2025,yang2025vsibench,zhang2025spar,azuma2022scanqa,ma2023sqa3d,spatialforge2026}. SpatialVLM~\cite{chen2024spatialvlm} studies spatial question answering with large-scale spatial supervision, while SpatialRGPT~\cite{spatialrgpt2024} grounds spatial relationships in image regions. SpatialUAV~\cite{zhang2026spatialuav} provides a benchmark for spatial intelligence in low-altitude UAV perception, collaboration, and motion. These works establish the importance of spatially grounded reasoning and provide relevant evaluation settings~\cite{wu2026spatialscore,xu2026citycube,zhan2026uavbench,dai2025mmuavbench,zhao2025urbanvideobench,zha2026aircopbench}. In contrast, we investigate whether spatial reasoning learned from hierarchical 3D-grounded cross-view supervision can be transferred to active observation selection. CrossView3D organizes its supervision around local visual structures, cross-view physical entity associations, and global spatial relationships.

\noindent\textbf{Cross-view data and localization.}
Cross-view localization relates observations captured from different platforms or viewpoints~\cite{hu2018cvmnet,zhu2021vigor,zhu2022transgeo}. University-1652~\cite{zheng2020university1652} provides ground, synthetic drone-view, and satellite imagery for cross-view geo-localization. VICI~\cite{zhang2025vici} retrieves satellite candidates for narrow-field-of-view ground queries and uses VLM assistance for candidate reranking. AerialMegaDepth~\cite{vuong2025aerialmegadepth} addresses aerial--ground reconstruction using co-registered real ground images and pseudo-synthetic aerial views. These approaches provide relevant data and geometric techniques for cross-view perception. Our focus is different: rather than only retrieving or matching observations that are already available~\cite{sun2021loftr,lindenberger2023lightglue}, we use learned cross-view spatial reasoning to select or predict an additional observation that can benefit a downstream geometric estimator.

\noindent\textbf{Active localization and viewpoint planning.}
Active localization methods use additional observations or actions to improve localization under limited sensing budgets~\cite{mi2025geoexplorer,yao2026activegeo}. Active Neural Localization~\cite{chaplot2018active} combines a structured localization belief with a learned action policy to localize an agent in a known map. Active reconstruction and next-best-view methods instead seek observations that improve scene coverage or reconstruction quality~\cite{guedon2022scone,jiang2024fisherrf,xu2025area3d,jiang2025llmactive,connolly1985nextbestview,zeng2020viewplanning}. MAP-NBV~\cite{dhami2023mapnbv} studies multi-agent prediction-guided next-best-view planning, while MACARONS~\cite{guedon2023macarons} considers mapping and coverage anticipation. MAGICIAN~\cite{li2026magician} uses Imagined Gaussians and tree-search-based planning for long-term active mapping. These methods motivate the study of observation acquisition under limited budgets. Our work investigates a complementary approach: a VLM first learns 3D-grounded spatial reasoning from question-answer supervision and then uses this capability through prompting for different active perception objectives. Training uses neither downstream optimal-viewpoint labels nor acquisition trajectories.

%% file: paper/sections/03_framework.tex
\section{Method - CrossViewReasoner}
\label{sec:method}

Figure~\ref{fig:pipeline} outlines CrossViewReasoner, which transfers spatial reasoning learned from 3D-grounded supervision to active visual perception. It has two components.
First, we construct CrossView3D, a hierarchical spatial
question-answering dataset that connects local visual
structures, cross-view physical entity associations, and
global spatial relationships. We use this dataset to
adapt a pretrained vision-language model (VLM) for
cross-view spatial reasoning.
Second, we employ the resulting model as a viewpoint
planner for active localization and reconstruction,
without additional task-specific fine-tuning.

\subsection{Hierarchical 3D-Grounded Spatial Reasoning}
\label{sec:spatial_reasoning}

Learning spatial relationships across aerial and ground
views requires more than recognizing visual similarities.
The same physical structure may exhibit substantially
different appearances across viewpoints, while its
spatial relationships with surrounding objects remain
consistent. CrossView3D therefore provides hierarchical supervision linking visual structures, physical entities, and their 3D relationships.

\begin{figure*}[!t]
\centering
\includegraphics[width=\textwidth]{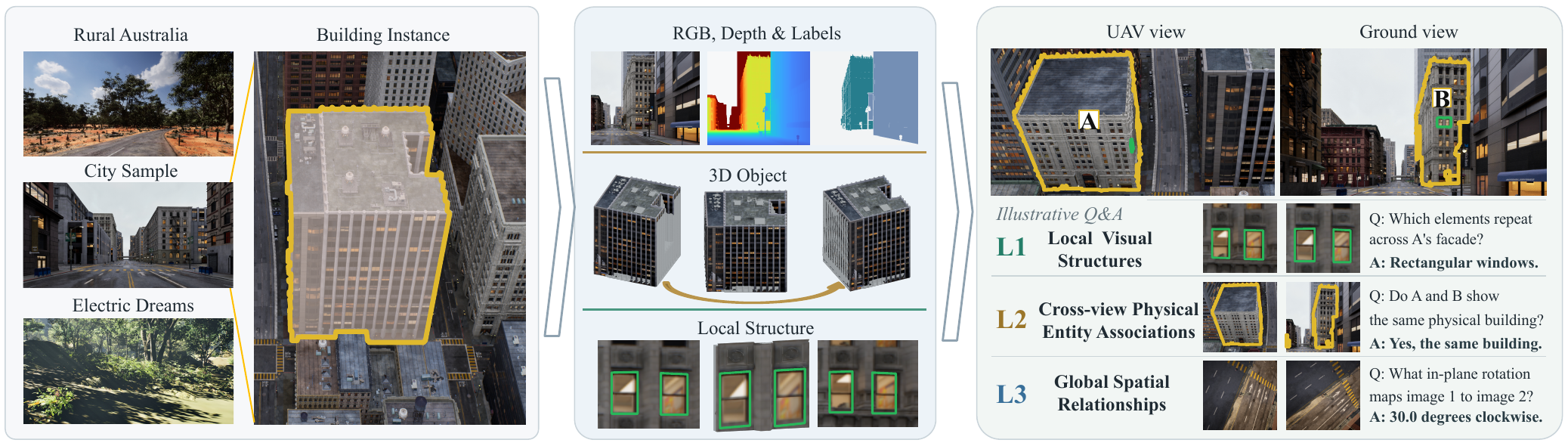}
\caption{\textbf{CrossView3D construction overview.}
Multi-view observations and 3D scene annotations support hierarchical spatial question answering at three levels (L1--L3).}
\label{fig:dataset_overview}
\end{figure*}

\subsubsection{CrossView3D Dataset}
\label{sec:crossview3d}

Figure~\ref{fig:dataset_overview} summarizes CrossView3D construction from multi-view observations, camera poses, depth, 3D objects, and physical entity annotations. The training scenes are City Sample~\cite{li2023matrixcity}, Rural Australia~\cite{garimella2026hercules}, and Electric Dreams~\cite{sun2026wildfirex}.

We leverage the underlying 3D geometry to establish
spatial correspondences that are difficult to infer
reliably from image appearance alone. Specifically,
ray--mesh intersections and depth consistency associate
image regions with 3D surfaces, while persistent
instance identities connect observations of the same
physical entity across viewpoints. Where available, part--parent annotations link local structures to their parent objects~\cite{mo2019partnet,nyffeler2025outdoorsg}.

Based on these geometric associations, we construct question-answer pairs at three levels of spatial reasoning:

\noindent\textit{L1: Local visual structures.}
This level focuses on recognizing and interpreting
individual scene elements, such as windows, facades,
roofs, and other structural components. Recognition and counting questions train the model to identify local geometric cues.

\noindent\textit{L2: Cross-view physical entity associations.}
This level establishes relationships between visual
observations and their underlying physical entities.
Questions require the model to determine whether
structures observed from different viewpoints belong
to the same object or share common physical surfaces.
This supervision supports object identity reasoning across changes in viewpoint and appearance.

\noindent\textit{L3: Global spatial relationships.}
This level addresses the spatial arrangement of
scene elements and viewpoints, including relative
directions, cross-view locations, and geometric
relationships between observations. These questions connect individual objects to the surrounding 3D scene.

Together, the three levels establish a progression
from identifying \emph{what} is observed, to
understanding \emph{which physical entity} it belongs
to, and finally reasoning about \emph{where} it lies
in the scene. 
This hierarchy connects local visual evidence with cross-view physical identity and global spatial organization, providing a foundation for selecting observations according to downstream perception objectives.

\subsubsection{Learning Cross-View Spatial Reasoning}
\label{sec:learning_reasoning}

Given the constructed CrossView3D dataset, we adapt
a pretrained VLM through supervised fine-tuning.
Each training example is represented as
$d_i=(\mathcal{I}_i,q_i,a_i)$, where
$\mathcal{I}_i$ denotes one or more RGB observations,
$q_i$ is a spatial question, and $a_i$ is the
corresponding answer. Image regions relevant to the
question may be explicitly highlighted.

We initialize CrossViewReasoner from Qwen3.6-27B
and employ QLoRA~\cite{dettmers2023qlora,hu2022lora}
for parameter-efficient adaptation. The model is
trained to predict the answer conditioned on the
visual observations and spatial question, using
the length-normalized supervised objective
\begin{equation}
\mathcal{L}_{\mathrm{SFT}}
=
-\frac{1}{N}
\sum_{i=1}^{N}
\frac{1}{|a_i|}
\log p_{\theta}
\left(a_i \mid \mathcal{I}_i,q_i\right),
\label{eq:spatial_sft}
\end{equation}
where $N$ is the number of training examples and
$|a_i|$ denotes the number of answer tokens.
The pretrained backbone remains frozen while
the trainable adapters are optimized.

By jointly learning from the three supervision
levels, CrossViewReasoner acquires spatial reasoning
capabilities that connect visual evidence across
viewpoints. Crucially, the model is trained only
on spatial question answering, without supervision
from downstream viewpoint planning trajectories
or reconstruction objectives.

\subsection{Spatial Reasoning for Active Visual Perception}
\label{sec:active_perception}

\begin{figure*}[!t]
\centering
\includegraphics[width=\textwidth]{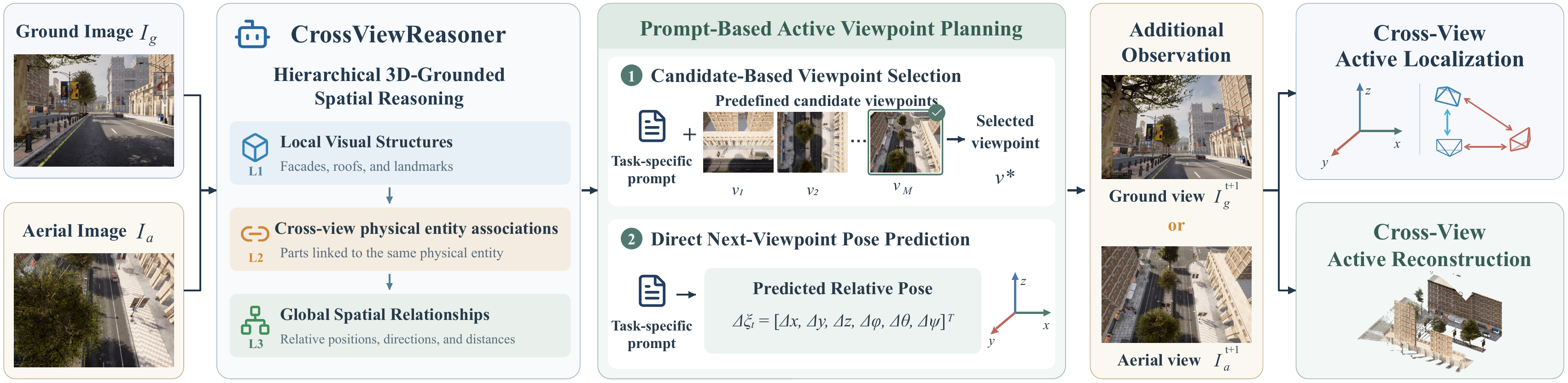}
\caption{\textbf{CrossViewReasoner for active visual perception.}
The spatially fine-tuned VLM guides viewpoint planning
through candidate-based selection or direct pose prediction,
enabling active localization and reconstruction.}
\label{fig:pipeline}
\end{figure*}

We leverage the spatial reasoning capabilities learned
from CrossView3D to guide active visual perception,
without additional task-specific fine-tuning.
As illustrated in Fig.~\ref{fig:pipeline},
CrossViewReasoner supports two complementary
viewpoint planning interfaces.
In \textit{candidate-based selection}, the model
identifies an informative view from a predefined
candidate set. In \textit{direct viewpoint prediction},
it predicts a continuous 6-DoF relative camera pose
for the next observation. Both interfaces are driven
by task-specific prompts while keeping the model
parameters fixed.

\noindent\textbf{Cross-view active localization.}
Given an initial ground--aerial image pair
$(I_g,I_a)$, the objective is to estimate their
relative camera pose $\mathbf{T}_{a\leftarrow g}$.
The substantial viewpoint gap between ground and
aerial observations often makes direct geometric
matching challenging. We therefore introduce an
active localization strategy that acquires an
additional observation from either platform to
provide complementary visual evidence for estimating
the relative pose of the original image pair.
Specifically, CrossViewReasoner determines the
next observation through candidate-based selection
or direct relative pose prediction. The acquired
image $I_{\mathrm{new}}$ is combined with the
initial pair, and a pretrained geometric estimator,
such as $\pi^3$, DA3, or AerialMegaDepth, estimates
$\mathbf{T}_{a\leftarrow g}$ from the expanded
observation set
$\{I_g,I_a,I_{\mathrm{new}}\}$.
This formulation separates viewpoint planning
from geometric pose estimation, allowing the
learned spatial reasoning capability to guide
the acquisition of additional localization evidence
without modifying the underlying pose estimator.

\noindent\textbf{Cross-view active reconstruction.}
Active reconstruction aims to improve scene coverage
and reconstruction quality by progressively acquiring
informative observations under a limited budget.
At each planning step, CrossViewReasoner reasons
about the available observations to identify
under-observed regions and predict a viewpoint
that provides complementary scene information
while maintaining sufficient geometric overlap.
The newly acquired observation is incorporated
into the current observation set, which serves
as context for subsequent planning steps.
This process continues until the prescribed
acquisition budget is reached.

The planning interface depends on the acquisition setting. For candidate-based acquisition, the model selects an image from a predefined pool. For direct viewpoint prediction, it predicts a continuous relative camera pose that can be used to acquire a new observation. Both interfaces use one spatially fine-tuned VLM, without separate planning models.

%% file: paper/updated_experiments.tex
\section{Experiments}
\label{sec:experiments}

We evaluate whether 3D-grounded spatial reasoning learned from CrossView3D can transfer to active visual perception without task-specific viewpoint planning supervision. Our experiments address three questions: (i) Does hierarchical spatial supervision improve spatial reasoning on an independent benchmark? (ii) Can the resulting model identify informative additional observations for cross-view localization? (iii) Can sequential acquisition improve 3D reconstruction in simulation and on a real-world campus?

\noindent\textbf{Implementation details.}
\label{sec:exp_impl}
CrossViewReasoner is initialized from Qwen3.6-27B and fine-tuned on CrossView3D using QLoRA on eight NVIDIA A100 GPUs. The training set contains 59,323 question--answer pairs spanning local visual structures (L1), cross-view physical entity associations (L2), and global spatial relationships (L3). Importantly, the supervision contains neither optimal next-viewpoint annotations nor active perception trajectories. All downstream active-perception experiments use the same spatially fine-tuned checkpoint, adapted to different tasks and viewpoint-planning formulations solely through prompting. We denote the original, unfine-tuned backbone as \emph{Base Qwen}.

\subsection{Evaluation of Spatial Reasoning}
\label{sec:exp_reasoning}

\noindent\textbf{Transfer to SpatialUAV.}
We first investigate whether spatial reasoning learned from
CrossView3D generalizes to unseen environments and reasoning
tasks. We evaluate CrossViewReasoner on SpatialUAV~
\cite{zhang2026spatialuav}, an independent benchmark
comprising 13 non-motion spatial reasoning tasks.
SpatialUAV is not used for training, checkpoint selection,
or prompt optimization.

Table~\ref{tab:spatial_reasoning} reports the zero-shot results
on SpatialUAV. Its overall score of 58.05 exceeds the pretrained backbone by 11.43 percentage points. Notably, the improvements are particularly
pronounced on cross-view reasoning tasks, with AA-CR increasing
from 61.90 to 92.14 and AG-CR from 58.20 to 83.00.
While CrossViewReasoner does not outperform all general-purpose
VLMs on every task, its consistent improvements over the
pretrained backbone demonstrate the effectiveness of CrossView3D
supervision in learning transferable spatial reasoning capabilities.

\begin{table*}[t]
\centering
\caption{Zero-shot spatial reasoning on SpatialUAV~\cite{zhang2026spatialuav} (\%).
Overall is the mean across 13 tasks.
Human, Random, and GPT-Astra are included as references.
\textbf{Best} and \underline{second-best} results among evaluated models
(excluding references) are highlighted.}
\label{tab:spatial_reasoning}
\begingroup
\fontsize{9}{11}\selectfont
\setlength{\tabcolsep}{2pt}
\renewcommand{\arraystretch}{1.25}

\begin{tabular*}{\textwidth}{
@{\extracolsep{\fill}}l*{14}{r}@{}
}
\toprule
Method
& RR & AD & DR & DC
& AA-CR & AA-SA & AA-OM & AA-CT & AA-OR
& AG-SA & AG-CR & AG-VT & AG-PP
& Overall \\
\midrule
Human
& 99.3 & 100.0 & 95.4 & 97.6
& 99.5 & 92.9 & 85.6 & 40.2 & 98.3
& 92.7 & 97.8 & 98.2 & 96.4 & 91.84 \\
Random
& 8.0 & 17.7 & 7.5 & 9.2
& 26.9 & 0.8 & 1.4 & 0.9 & 25.4
& 1.0 & 22.6 & 5.3 & 14.6 & 10.87 \\
GPT-Astra
& 78.05 & 76.47 & 60.88 & 72.80
& 91.43 & 65.93 & 60.85 & 19.74 & 68.25
& 77.51 & 88.20 & 81.58 & 73.61 & 70.41 \\
\midrule
GPT-5.4
& 56.7 & 64.7 & 50.6 & 53.6
& \textbf{92.6} & \underline{32.8}
& \textbf{28.8} & \underline{8.2} & \textbf{49.2}
& \underline{44.2} & 79.8 & 54.0 & 45.8
& \underline{50.85} \\
Gemini-3.1-Flash
& \textbf{72.1} & \underline{76.5} & 53.6 & 64.4
& 46.9 & 31.6 & 6.1 & 7.2 & 36.5
& 41.2 & 65.2 & 60.5 & \underline{54.9} & 47.44 \\
Claude-Opus-4-7
& \underline{71.3} & 64.7 & 39.1 & 60.2
& 85.7 & 26.2 & \underline{22.2} & 5.4 & 22.2
& 0.0 & \underline{80.4} & 0.0 & 51.4 & 40.68 \\
SpatialVLM~\cite{chen2024spatialvlm}
& 30.8 & 5.9 & 8.4 & 32.6
& 26.7 & 5.1 & 9.0 & 8.0 & 20.6
& 8.4 & 24.6 & 38.2 & 4.2 & 17.12 \\
VST-7B-SFT~\cite{yang2026vst}
& 47.1 & 8.8 & 9.9 & 47.5
& 15.5 & 2.4 & 3.8 & 7.7 & \underline{46.0}
& 2.1 & 23.4 & 10.5 & 20.8 & 18.88 \\
Qwen3.5-9B
& 70.0 & 64.7 & 51.0 & 66.3
& 37.9 & 11.1 & 7.1 & 6.2 & 33.3
& 21.7 & 37.0 & \textbf{64.5} & 36.1
& 38.99 \\
\midrule
Base Qwen
& 66.2 & \underline{76.5}
& \underline{60.4} & \underline{69.7}
& 61.9 & 24.7 & 9.0 & 7.4 & 33.3
& 36.5 & 58.2 & 47.4 & \underline{54.9} & 46.62 \\
\textbf{Ours}
& 68.27 & \textbf{82.35}
& \textbf{65.93} & \textbf{70.88}
& \underline{92.14} & \textbf{40.43}
& 13.68 & \textbf{10.04} & 42.86
& \textbf{55.79} & \textbf{83.00}
& \underline{60.53} & \textbf{68.75}
& \textbf{58.05} \\
\bottomrule
\end{tabular*}
\endgroup
\end{table*}

\noindent\textbf{Effect of hierarchical spatial supervision.}
We evaluate the contribution of each supervision level
on SpatialUAV. The full model achieves an overall score
of 58.05\%, while removing L1, L2, and L3 reduces the
score to 56.09\%, 53.13\%, and 56.00\%, respectively.
Full achieves the highest overall score among these variants;
removing cross-view entity associations (L2) yields the largest
decrease.

\subsection{Cross-View Active Localization}
\label{sec:exp_localization}

We investigate whether spatial reasoning can guide the acquisition
of an additional observation to improve relative pose estimation
from an initial ground--aerial image pair. CrossViewReasoner
predicts the next viewpoint, while a separate geometric pose
estimator uses the additional image to estimate the relative pose
of the original pair. We evaluate three pose estimators:
$\pi^3$~\cite{wang2025pi3}, DA3~\cite{lin2025da3}, and
AerialMegaDepth~\cite{vuong2025aerialmegadepth}, using rotation
error $e_R$ and translation-direction error $e_t$ (both in degrees).
Additional views can be acquired from the UAV (U) or ground (G).

We consider two viewpoint planning formulations:
\emph{candidate-based viewpoint selection}, where the model
chooses from five predefined candidate views constructed from
CrossGeo~\cite{wang2026crossgeo}, and
\emph{direct next-viewpoint pose prediction}, where the model
directly predicts the relative pose of the next observation
without a predefined candidate pool.

We consider four observation settings:
(1) \emph{Initial Pair}, using only the initial ground--aerial
image pair;
(2) \emph{Random}, adding one randomly selected observation;
(3) \emph{Base Qwen}, using the pretrained VLM to predict the
next viewpoint; and
(4) \emph{CrossViewReasoner}, using the spatially fine-tuned VLM
for viewpoint planning.
For candidate-based selection, we additionally compare against SuperPoint+SuperGlue (SP+SG)~\cite{detone2018superpoint,sarlin2020superglue}, which scores each candidate by the number of valid local feature matches.

\noindent\textbf{Candidate-based viewpoint selection.}
Table~\ref{tab:active_localization}(a) shows that CrossViewReasoner improves over Base Qwen across all three pose estimators and both acquisition platforms. With AerialMegaDepth, for example, UAV translation-direction error decreases from $4.83^\circ$ to $3.28^\circ$, while ground translation-direction error decreases from $7.24^\circ$ to $4.47^\circ$. The improvements over the unfine-tuned backbone suggest that 3D-grounded reasoning helps identify candidate observations that are useful for subsequent geometric estimation.

\begin{figure}[!b]
\centering
\includegraphics[width=\columnwidth]{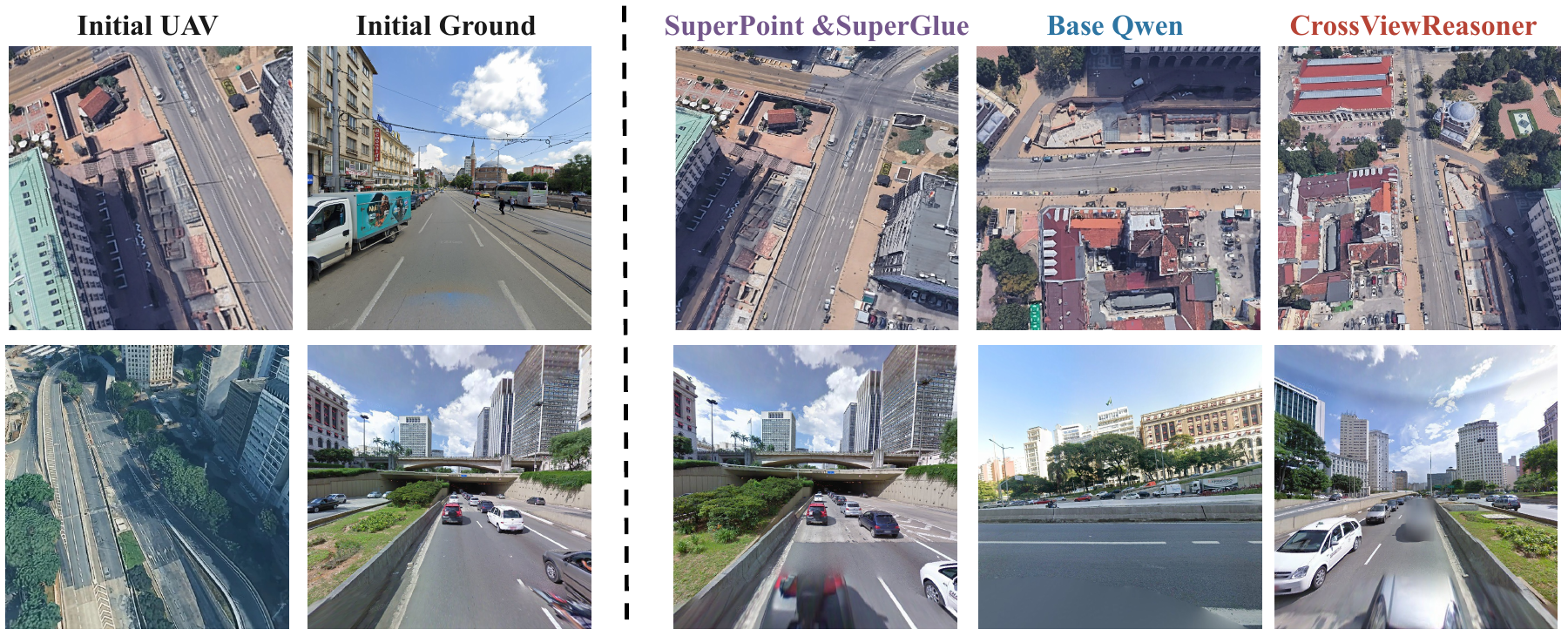}
\caption{Candidate-based active localization on CrossGeo. Top/bottom: UAV/ground acquisition. SP+SG is evaluated only in candidate-based selection.}
\label{fig:active_loc_sp_sg}
\end{figure}

Figure~\ref{fig:active_loc_sp_sg} compares candidate selections. SP+SG ranks views by valid local feature matches, prioritizing appearance similarity. In cross-view scenes, this criterion may favor repeated or distant structures and does not necessarily identify a view that provides complementary geometric evidence. CrossViewReasoner instead selects complementary views using learned cross-view spatial relationships.

\noindent\textbf{Direct next-viewpoint pose prediction.}
Table~\ref{tab:active_localization}(b) evaluates the setting in which CrossViewReasoner predicts the next viewpoint pose directly. Relative to Base Qwen, UAV translation-direction error decreases from $4.16^\circ$ to $3.21^\circ$ with $\pi^3$, from $7.09^\circ$ to $5.26^\circ$ with DA3, and from $23.12^\circ$ to $17.12^\circ$ with AerialMegaDepth. Rotation errors also decrease across these estimators, and the ground acquisition results show the same overall pattern.
These results indicate that the learned spatial reasoning capability can support both candidate ranking and continuous next-viewpoint prediction without task-specific parameter updates.

The candidate-based and direct-prediction formulations are evaluated on different test cases. Their absolute localization errors should therefore not be compared directly. Instead, the improvements over Base Qwen within each formulation provide evidence that the same spatially fine-tuned model can support distinct viewpoint-planning interfaces. 

\begin{table*}[t]
\centering
\caption{Cross-view active localization with three geometric pose estimators.
Rotation error $e_R$ and translation-direction error $e_t$ are in degrees ($\downarrow$).
U/G denotes UAV/ground observation acquisition.
}
\label{tab:active_localization}
\begingroup
\fontsize{9}{11}\selectfont
\setlength{\tabcolsep}{2.0pt}
\renewcommand{\arraystretch}{1.1}

\begin{tabular*}{\textwidth}{@{\extracolsep{\fill}}l*{12}{r}@{}}
\toprule
\multicolumn{13}{l}{\textbf{(a) Candidate-based viewpoint selection}}\\
\midrule
& \multicolumn{4}{c}{$\pi^3$~\cite{wang2025pi3}}
& \multicolumn{4}{c}{DA3~\cite{lin2025da3}}
& \multicolumn{4}{c}{AerialMegaDepth~\cite{vuong2025aerialmegadepth}}\\
\cmidrule(lr){2-5}
\cmidrule(lr){6-9}
\cmidrule(lr){10-13}
Strategy
& U-$e_R$ & U-$e_t$ & G-$e_R$ & G-$e_t$
& U-$e_R$ & U-$e_t$ & G-$e_R$ & G-$e_t$
& U-$e_R$ & U-$e_t$ & G-$e_R$ & G-$e_t$\\
\midrule
Initial Pair
& 6.27 & 5.14 & 6.27 & 3.44
& 7.23 & 6.80 & 7.23 & 6.80
& 8.85 & 10.08 & 8.85 & 10.08\\

Random
& 6.32 & 5.62 & 6.15 & 3.42
& 7.35 & 7.39 & 7.29 & 7.29
& 7.01 & 5.84 & 7.57 & 8.80\\

SP+SG~\cite{detone2018superpoint,sarlin2020superglue}
& 6.31 & 4.10 & 6.45 & 3.99
& 7.19 & 7.31 & 7.30 & 7.38
& 7.35 & 6.33 & 6.60 & 7.81\\

Base Qwen
& 5.37 & 3.87 & 5.26 & 3.49
& 6.19 & 6.31 & 6.37 & 6.36
& 6.06 & 4.83 & 6.48 & 7.24\\

\textbf{CrossViewReasoner}
& \textbf{5.08} & \textbf{3.55} & \textbf{5.23} & \textbf{3.37}
& \textbf{5.33} & \textbf{5.74} & \textbf{6.13} & \textbf{6.22}
& \textbf{4.67} & \textbf{3.28} & \textbf{6.21} & \textbf{4.47}\\
\bottomrule
\end{tabular*}

\vspace{1mm}

\begin{tabular*}{\textwidth}{@{\extracolsep{\fill}}l*{12}{r}@{}}
\toprule
\multicolumn{13}{l}{\textbf{(b) Direct next-viewpoint pose prediction}}\\
\midrule
& \multicolumn{4}{c}{$\pi^3$~\cite{wang2025pi3}}
& \multicolumn{4}{c}{DA3~\cite{lin2025da3}}
& \multicolumn{4}{c}{AerialMegaDepth~\cite{vuong2025aerialmegadepth}}\\
\cmidrule(lr){2-5}
\cmidrule(lr){6-9}
\cmidrule(lr){10-13}
Strategy
& U-$e_R$ & U-$e_t$ & G-$e_R$ & G-$e_t$
& U-$e_R$ & U-$e_t$ & G-$e_R$ & G-$e_t$
& U-$e_R$ & U-$e_t$ & G-$e_R$ & G-$e_t$\\
\midrule
Initial Pair
& 3.07 & 5.29 & 2.41 & 0.90
& 2.83 & 10.17 & 0.40 & 1.11
& 16.76 & 46.03 & 1.50 & 1.65\\

Random
& 3.76 & 6.96 & 2.01 & 0.98
& 4.50 & 16.45 & 0.59 & 7.69
& 18.04 & 51.79 & 1.92 & 2.28\\

Base Qwen
& 2.52 & 4.16 & 1.45 & 0.75
& 2.41 & 7.09 & 0.36 & 0.76
& 9.58 & 23.12 & 1.20 & 1.38\\

\textbf{CrossViewReasoner}
& \textbf{2.27} & \textbf{3.21} & \textbf{1.07} & \textbf{0.69}
& \textbf{2.05} & \textbf{5.26} & \textbf{0.31} & \textbf{0.53}
& \textbf{6.75} & \textbf{17.12} & \textbf{1.15} & \textbf{1.36}\\
\bottomrule
\end{tabular*}

\endgroup
\end{table*}

\subsection{Cross-View Active Reconstruction}
\label{sec:exp_reconstruction}
We next investigate whether spatial reasoning can guide \emph{sequential} observation acquisition to improve 3D reconstruction.
We evaluate single-platform acquisition in CARLA,
where UAV and ground viewpoints are planned
separately, and a real-world campus setting, where aerial and ground observations are acquired sequentially and jointly used for reconstruction. 
Unlike active localization, which acquires one additional observation to improve a relative pose estimate, active reconstruction repeatedly plans new viewpoints to increase scene coverage and reconstruction quality.

\noindent\textbf{Reconstruction in CARLA.}
We evaluate active reconstruction in CARLA~\cite{dosovitskiy2017carla} using separately collected sets of 1,000 UAV and 1,000 ground development scenes. At each planning step, the model receives the acquired image history, determines the next viewpoint, and incorporates the newly acquired image before making another decision. Both CrossViewReasoner and Base Qwen use this same history-based procedure, with context compression when necessary.

We compare against Base Qwen and MAGICIAN~\cite{li2026magician}, a geometry-based active reconstruction approach that estimates occupancy and observation novelty using Imagined Gaussians and performs beam-search planning. We adapt its sensor and action interface to CARLA while retaining its geometric planning mechanism. For ground acquisition, all policies are restricted to a bounded region at ground-camera height. 
Following MAGICIAN~\cite{li2026magician}, we measure coverage (C) and F-score (F) at a 0.2\,m tolerance for observation counts of 5, 10, 20, and 50. For UAV acquisition, these counts represent the \emph{total} number of images, including the initial observations; for ground acquisition, they represent \emph{additional} images beyond the initial pair. 

Table~\ref{tab:carla_reconstruction} shows that CrossViewReasoner achieves the highest coverage and F-score across the evaluated observation budgets for both UAV and ground acquisition. For UAV acquisition, the methods perform comparably with five images, while the advantage of CrossViewReasoner becomes more pronounced as the observation budget increases. At 50 images, it achieves 94.27\% coverage and 95.61\% F-score, outperforming MAGICIAN by 5.75 and 5.10 percentage points, respectively, and Base Qwen by 3.25 and 2.78 points. For ground acquisition, CrossViewReasoner achieves 36.24\% coverage with only five additional images, compared with 18.68\% for MAGICIAN. Its advantage persists at larger budgets, reaching 87.01\% coverage with 50 additional images. The growing advantage with increasing observation budgets suggests that spatial reasoning provides useful guidance over repeated acquisition decisions.

\begin{figure}[t]
\centering
\includegraphics[width=\columnwidth]{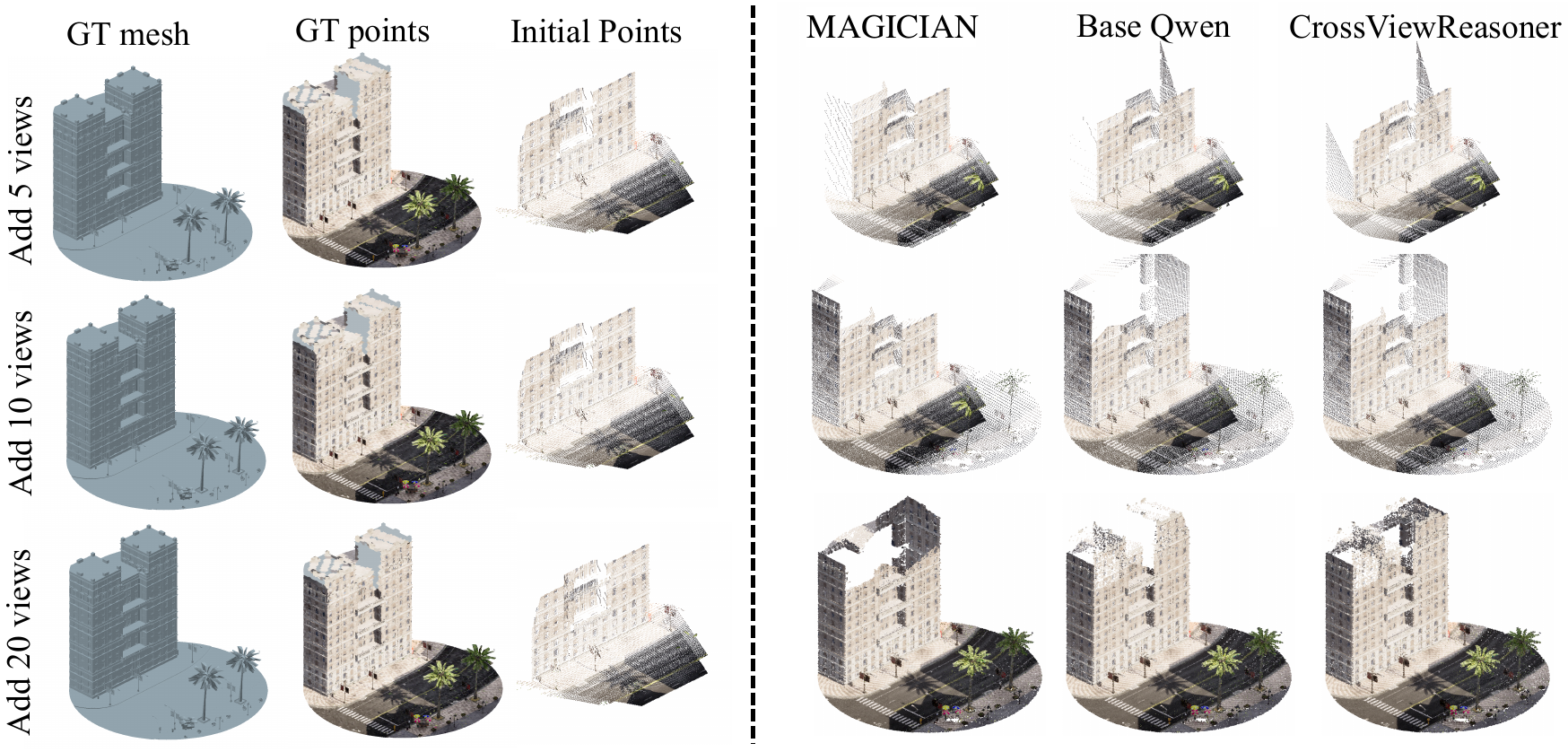}
\caption{Qualitative active reconstruction in CARLA at 5, 10, and 20 additional views. Left: reference and initial points. Right: MAGICIAN, Base Qwen, and CrossViewReasoner. CrossViewReasoner better preserves global structure as observations increase.}
\label{fig:active_reconstruction_examples}
\end{figure}

Fig.~\ref{fig:active_reconstruction_examples} shows qualitative results
at 5, 10, and 20 acquired views. As the observation budget increases,
CrossViewReasoner better preserves building facades and ground structures,
whereas MAGICIAN and Base Qwen tend to improve local details while leaving
larger structural gaps. This is consistent with the coverage and F-score
gains in Table~\ref{tab:carla_reconstruction}.

\begin{table}[t]
\centering
\caption{Sequential active reconstruction in CARLA: coverage (C) and F-score (F) at 0.2\,m (\%, higher is better). UAV counts are total images ($k$T); ground counts are additional images ($+k$).}
\label{tab:carla_reconstruction}
\begingroup
\scriptsize
\setlength{\tabcolsep}{2pt}
\renewcommand{\arraystretch}{1.15}
\begin{tabular*}{\columnwidth}{@{\extracolsep{\fill}}l*{8}{r}@{}}
\toprule
\multicolumn{9}{l}{\textbf{UAV acquisition}}\\
\midrule
Policy & C$_{5T}$ & F$_{5T}$ & C$_{10T}$ & F$_{10T}$ & C$_{20T}$ & F$_{20T}$ & C$_{50T}$ & F$_{50T}$\\
\midrule
MAGICIAN & 54.37 & 68.68 & 72.54 & 80.70 & 82.28 & 86.15 & 88.52 & 90.51\\
Base Qwen & 54.41 & 68.71 & 72.89 & 80.97 & 83.70 & 87.05 & 91.02 & 92.83\\
\textbf{CrossViewReasoner} & \textbf{54.43} & \textbf{68.73} & \textbf{73.23} & \textbf{81.11} & \textbf{84.98} & \textbf{88.23} & \textbf{94.27} & \textbf{95.61}\\
\bottomrule
\end{tabular*}
\par\medskip
\begin{tabular*}{\columnwidth}{@{\extracolsep{\fill}}l*{8}{r}@{}}
\toprule
\multicolumn{9}{l}{\textbf{Ground acquisition}}\\
\midrule
Policy & C$_{+5}$ & F$_{+5}$ & C$_{+10}$ & F$_{+10}$ & C$_{+20}$ & F$_{+20}$ & C$_{+50}$ & F$_{+50}$\\
\midrule
MAGICIAN & 18.68 & 31.16 & 38.03 & 54.17 & 58.17 & 71.87 & 82.89 & 88.37\\
Base Qwen & 35.01 & 50.84 & 48.01 & 63.69 & 58.57 & 72.49 & 83.52 & 89.05\\
\textbf{CrossViewReasoner} & \textbf{36.24} & \textbf{52.17} & \textbf{49.39} & \textbf{65.03} & \textbf{61.49} & \textbf{74.47} & \textbf{87.01} & \textbf{91.89}\\
\bottomrule
\end{tabular*}
\endgroup
\end{table}

\begin{figure*}[t]
\centering
\includegraphics[width=\textwidth]{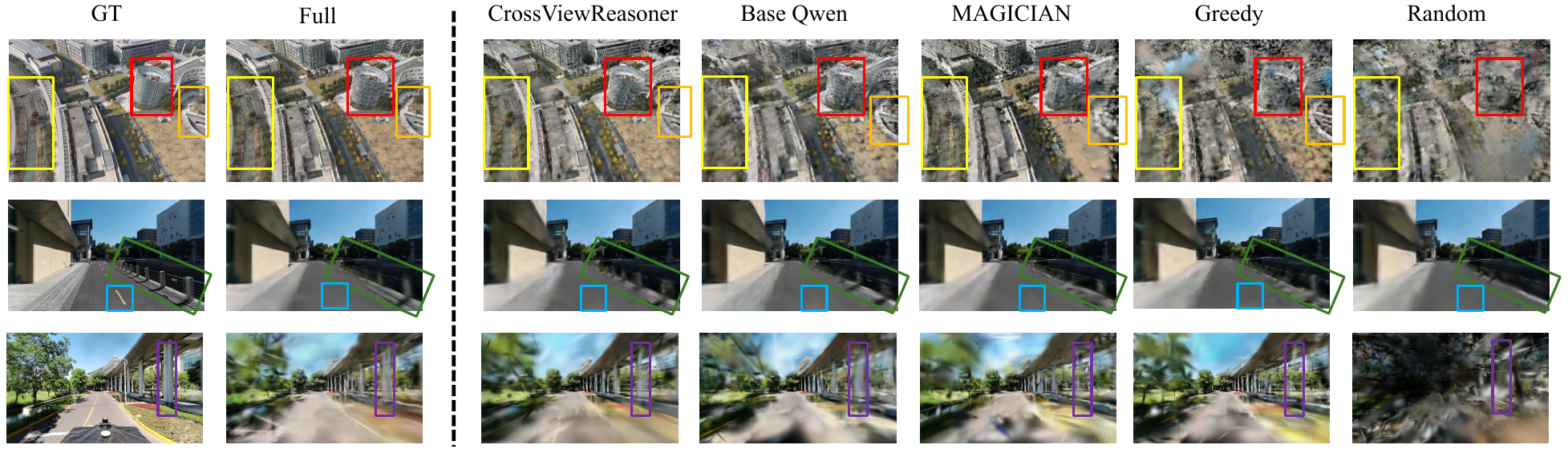}
\caption{Qualitative campus reconstruction under the fixed acquisition budget. The comparisons highlight scene regions where the different observation planning strategies affect reconstruction quality. The full-set result uses substantially more images and serves as a reference.}
\label{fig:campus_qualitative}
\end{figure*}

\Needspace{3\baselineskip}
\noindent\textbf{Real-world campus reconstruction.}
We evaluate CrossViewReasoner on a real-world campus covering approximately $350{,}000\,\mathrm{m}^2$. The experiment consists of three successive stages: budget calibration, sequential active observation acquisition, and joint 3D reconstruction. Importantly, the UAV acquisition stage is completed first; ground-level viewpoint planning and acquisition are performed afterward.

\noindent\textbf{Budget calibration.}
We first determine the observation budget for each platform using a greedy coverage procedure. For UAV acquisition, we use an existing flight sequence containing 9,000 images, split into 80\% candidate images and 20\% held-out test images. For ground acquisition, we use 13,792 images collected from a full traversal along campus roads. The greedy procedure is applied independently to the two reference collections, progressively adding images that maximize newly covered ground-plane area until the target coverage is reached. This yields budgets of 607 UAV images and 4,011 ground images, respectively. These budgets account for approximately 20.3\% of the combined reference collections and are fixed across all planning methods to ensure a consistent acquisition constraint.

\noindent\textbf{Stage 1: UAV image selection.}
We first perform UAV acquisition. The 7,200 images in the UAV candidate pool are provided to CrossViewReasoner, which iteratively selects one informative image at a time without revisiting previously selected candidates. The process continues until the UAV budget of 607 images is reached. To accommodate the large candidate pool within the available GPU memory, we employ token compaction to reduce visual-token overhead.

\noindent\textbf{Stage 2: Ground-level viewpoint acquisition.}
 Only after the UAV acquisition stage has been completed do we proceed to ground-level acquisition. Unlike the candidate-based UAV stage, ground acquisition uses direct next-viewpoint prediction. At each step, CrossViewReasoner predicts a continuous relative camera pose for the next informative ground-level observation. A ground robot then moves to the predicted location and physically captures a new image. This process is repeated until the ground acquisition budget of 4,011 images is reached. The same spatially fine-tuned VLM is used in both stages through task-specific prompting, without additional task-specific fine-tuning.

\noindent\textbf{Joint reconstruction and evaluation.}
The acquired UAV and ground images are jointly used to reconstruct the campus scene with Urban-GS~\cite{wang2026urbangs}. We compare CrossViewReasoner against Random, MAGICIAN, and Base Qwen under the same UAV and ground acquisition budgets. Reconstruction using the complete available image collections is reported as a higher-budget reference. For evaluation, the held-out 20\% of UAV flight images serve as UAV test views. Ground-level rendering quality is evaluated on a separate sparse traversal whose camera poses do not overlap with those of the actively acquired ground images. We report ground-plane coverage from the selected camera frusta and novel-view rendering quality using PSNR, SSIM~\cite{wang2004ssim}, and LPIPS~\cite{zhang2018lpips}.

As shown in Table~\ref{tab:campus_reconstruction}, CrossViewReasoner achieves 92.38\% coverage, outperforming Base Qwen and MAGICIAN by 6.66 and 8.84 percentage points, respectively. It also achieves the best rendering quality among the compared planning methods, with 20.73 dB PSNR, 0.68 SSIM, and 0.34 LPIPS. These results indicate that the selected observations improve both scene coverage and novel-view reconstruction quality. Figure~\ref{fig:campus_qualitative} compares reconstructed regions under the same acquisition budget.

\begin{table}[t]
\centering
\caption{
Real-world campus reconstruction with fixed
budgets.
The full image set provides an upper bound. 
}
\label{tab:campus_reconstruction}
\begingroup
\small
\setlength{\tabcolsep}{3pt}
\renewcommand{\arraystretch}{1.175}
\begin{tabular*}{\columnwidth}{@{\extracolsep{\fill}}lrrrr@{}}
\toprule
Method & Cov. $\uparrow$ & PSNR $\uparrow$ & SSIM $\uparrow$ & LPIPS $\downarrow$\\
\midrule
Full set (Upper Bound) & $\sim$100 & 22.78 & 0.73 & 0.29\\
\midrule
Random & 67.79 & 12.26 & 0.31 & 0.60\\
MAGICIAN & 83.54 & 19.91 & 0.63 & 0.37\\
Base Qwen & 85.72 & 20.06 & 0.65 & 0.37\\
\textbf{CrossViewReasoner} & \textbf{92.38} & \textbf{20.73} & \textbf{0.68} & \textbf{0.34}\\
\bottomrule
\end{tabular*}
\endgroup
\end{table}